\documentclass[pdflatex,sn-mathphys-num]{sn-jnl}%
\usepackage[T1]{fontenc}
\usepackage{graphicx}
\usepackage{amsmath}
\usepackage{newtxtext,newtxmath}%
\usepackage{booktabs,tabularx,array}
\usepackage{xcolor}
\usepackage{etoolbox}
\newcolumntype{Y}{>{\raggedright\arraybackslash}X}
\newcolumntype{C}{>{\centering\arraybackslash}X}

\newif\ifarxiv
\newcommand{\ESM}[2]{\ifarxiv#1\else#2\fi}%
\newcommand{\SMone}{\ESM{Supplementary Material~1}{Online Resource~1}}
\newcommand{\SMtwo}{\ESM{Supplementary Material~2}{Online Resource~2}}
\newcommand{\TabSexperiments}{S2}
\newcommand{\TabSdetector}{S6}
\newcommand{\TabSthreshold}{S21}
\newcommand{\TabSfroc}{S16}
\newcommand{\TabSdose}{S15}
\newcommand{\coderepo}{\url{https://github.com/odenisa18/RegionalNoise-LDCT}}

\makeatletter
\patchcmd{\@maketitle}{Contributing authors:}{E-mail:}{}{\PackageWarning{preamble_EN}{e-mail label not patched}}
\makeatother
\arxivtrue
\hypersetup{pdftitle={Beyond Global Noise Matching: Regional Noise Magnitude in Low-Dose CT Robustness Assessment of
Lung Nodule Detection}, pdfauthor={Andreea-Denisa Olaru, Stelian Spînu}}
\makeatletter
\renewcommand{\email}[1]{\global\advance\emailcnt by 1\relax
  \ifx\authemail\@empty\else\g@addto@macro\authemail{;\ }\fi
  \g@addto@macro\authemail{\textcolor{blue}{#1}}}
\makeatother

\begin{document}

\title[Beyond Global Noise Matching]{Beyond Global Noise Matching: Regional Noise Magnitude in Low-Dose CT Robustness
Assessment of Lung Nodule Detection}

\author[1]{\fnm{Andreea-Denisa} \sur{Olaru}}\email{odenisa18@gmail.com}
\author[1]{\fnm{Stelian} \sur{Sp\^{\i}nu}}\email{stelian.spinu@mta.ro}

\affil[1]{\orgdiv{Faculty of Information Systems and Cyber Security}, \orgname{Military Technical Academy ``Ferdinand
I''}, \orgaddress{\city{Bucharest}, \country{Romania}}}

\abstract{\unboldmath Assessing lung nodule detector robustness under simulated exposure reduction in computed
tomography (CT) requires noise models reproducing the image properties relevant to detection. We examined how noise
texture and regional noise magnitude change such estimates. A virtual-sinogram simulator and four image-domain models
(white or noise power spectrum [NPS]-shaped, with uniform or spatially varying amplitude) were calibrated on 10
Mayo patients and compared with a projection-noise-insertion reference on 40 others. A fixed three-dimensional
RetinaNet was evaluated on 888 LUNA16 (LUng Nodule Analysis 2016) scans (1186 nodules) with out-of-fold predictions. The simulator
underestimated soft-tissue noise by 7.7\% and reproduced lung noise within $-0.9\%$; the uniform
models overestimated lung noise by 23--25\% after clipping and 20--24\% at the detector input. At 10\% of the original
acquired exposure, the competition performance metric (CPM) fell from 0.925 to 0.887. In an empirically defined
moderate-noise stratum, the uniform NPS model differed from the simulator by $-0.0306$, and $-0.0025$ after lung
noise matching (paired change $+0.0281$; 95\% confidence interval $+0.0195$ to $+0.0344$); a technical replication of tissue matching on the same scans confirmed the initial discrepancy ($-0.0252$). In a factorial design, the local variance map recovered
about 76\% (64--90\%) of the discrepancy, leaving $-0.0068$ ($-0.0119$ to $-0.0024$); under this matching convention, NPS and white noise differed, partly perhaps because
resampling attenuated white noise, and texture interacted with regional amplitude. The DICaugment NPS augmentation, matched in tissue, showed a similar discrepancy. Robustness estimates depended on
regional noise magnitude and texture, supporting regional validation of low-dose CT simulators.}


\maketitle

\section{Introduction}\label{sec:intro}

Deep-learning lung nodule detectors are usually trained and compared on public collections such as LUNA16 (\emph{LUng
Nodule Analysis 2016}), derived from the LIDC-IDRI database (\emph{Lung Image Database Consortium and Image Database
Resource Initiative})~\cite{luna16,lidc,tcialidc}. The scans in these collections were acquired with very different
protocols and exposures, most of them above the level used in low-dose computed tomography (CT) screening. To learn how
a detector behaves on noisier images without exposing patients again, researchers generate low-dose versions of
existing scans and measure how much performance drops. The outcome of such a test depends, however, on an element that
is rarely discussed: the model used to add the noise.

Low-dose simulation methods form two families. Noise insertion into the projection data follows the acquisition
statistics most faithfully and serves as the reference where these data are available~\cite{yu2012,zeng2015,moen2021};
in public collections, projections are almost always missing. The other family works on the reconstructed image. Some
methods add noise shaped by the noise power spectrum (NPS), with a local NPS and a local variance map~\cite{divel2020}.
Others reproject the image into a virtual sinogram, insert the noise there and reconstruct it~\cite{kim2014,alsaihati2025}.
Scanner-specific simulators~\cite{tunissen2024} and algorithms for photon-counting detectors~\cite{pcd2024} also exist. These methods are usually validated by comparing noise magnitude and texture with a reference, using metrics
such as those proposed by Task Group 233 of the American Association of Physicists in Medicine (AAPM)~\cite{tg233}, in
soft-tissue regions or in uniform phantoms~\cite{alsaihati2025,tunissen2024,pcd2024}.

In robustness studies of artificial intelligence (AI) systems, the noise model tends to appear as an implementation
detail, and its amplitude is usually set by \emph{global matching}: a single scaling of the noise, calibrated so that the
noise measured in soft tissue matches the target exposure. Mostofa and colleagues proposed a physics-informed augmentation with stationary
noise shaped by the NPS of each reconstruction kernel, to train a false-positive reduction network; the authors note
that the model does not include the spatial variation of the noise amplitude caused by local
attenuation~\cite{mostofa2026}. Soliman evaluated a RetinaNet detector pretrained on LUNA16 on LIDC-IDRI cases with
low dose simulated by Gaussian noise added to the image, with increased slice thickness and with a smoother kernel, and
reported that slice thickness and kernel limited detection more than noise did~\cite{soliman2026}. In a preprint,
Soliman perturbed LIDC-IDRI scans at magnitudes not calibrated to a particular scanner and found that noise lowered the
detection confidence of a RetinaNet mainly for nodules below 6\,mm~\cite{soliman2026b}. Zeng and colleagues
described a virtual CT workflow for evaluating AI in screening~\cite{zeng2025}, and Tsanda and colleagues evaluated the
dose robustness of anatomical segmentation models~\cite{tsanda2024}. How differences between simulation models, in
particular the regional distribution of the noise amplitude, affect the estimated robustness of a fixed 3D detector
under paired evaluation remains insufficiently studied. Table~\ref{tab:positioning} places the present study relative
to the closest works.

\begin{table}[htbp]
\caption{Position of the study relative to the closest works}
\label{tab:positioning}
\footnotesize\setlength{\tabcolsep}{4pt}
\begin{tabularx}{\linewidth}{@{}>{\raggedright\arraybackslash}p{2.3cm} Y Y Y@{}}
\toprule
Work & Main objective & Noise model & Distinctive element relative to our study \\
\midrule
Divel and Pelc, 2020~\cite{divel2020} & Realistic noise insertion in the reconstructed image & Local NPS and local
variance maps & Simulation method; does not evaluate the robustness of a detector \\
Mostofa et al., 2026~\cite{mostofa2026} & Physics-informed augmentation for detector robustness & Stationary,
kernel-specific NPS & Intervention at training; amplitude without spatial variation \\
Soliman, 2026~\cite{soliman2026,soliman2026b} & Robustness of a RetinaNet to dose, slice thickness and kernel &
Gaussian noise added to the image; physics-guided degradation & One noise model per study, with magnitudes not
calibrated to a scanner; simulation models are not compared \\
Present study & Influence of the noise model on the estimated robustness & Virtual sinogram; image-domain models, uniform
and with a local map; a public tool & Paired comparison at equal noise in tissue; controlled interventions on the
regional distribution \\
\botrule
\end{tabularx}
\end{table}

The absence of this comparison matters for two reasons. First, in projection data the noise variance depends on the
attenuation along each ray, and the noise of a reconstructed voxel results from all the rays that cross it, from the
bowtie filter and from the reconstruction. The regional distribution of the noise in a real slice is therefore not
uniform, and a uniform-amplitude model calibrated in soft tissue can place in the lung a noise level different from the
one the acquisition would produce. Second, in a heterogeneous collection ``10\% of the original acquired exposure'' means
very different absolute exposures and noise levels from one scan to another, so the nominal fraction describes the image
received by the detector only loosely.

The study addressed two hypotheses. \emph{Hypothesis H1} (dependence on the noise model): noise insertion models with
amplitude equalized in soft tissue can lead to different estimates of the robustness of a 3D lung nodule detector.
\emph{Hypothesis H2} (regional matching): equalizing the noise amplitude in the lung region, or introducing a local
variance map, reduces the difference between the robustness estimates obtained with a stationary NPS model and with the
virtual-projection simulator. This wording clarifies the scientific question and does not rewrite the hypotheses recorded in the dated protocol
(\SMone). H2 does not assume that regional amplitude explains most of the effect.

The contributions are methodological and experimental: (1) a protocol for paired evaluation of detector robustness that
combines regional validation of the noise models with out-of-fold evaluation on the whole LUNA16 cohort; (2) a
quantitative evaluation of the influence of the noise model on the estimated robustness, replicated with distinct noise
realizations; (3) a controlled investigation of the role of regional amplitude, through lung noise matching, a factorial
texture $\times$ local variance map design, a public augmentation tool and an audit of the noise up to the detector
input; (4) an analysis of how robustness depends on noise severity and on the acquisition. We do not propose a new
detector or a new simulation method: the idea of a local variance map belongs to the literature~\cite{divel2020}, and our
image-domain models are experimental implementations built to study the mechanism of the differences.

\section{Materials and Methods}\label{sec:methods}

\subsection{Study design}\label{sec:design}

\begin{figure}[htbp]\centering
\includegraphics[width=0.84\linewidth]{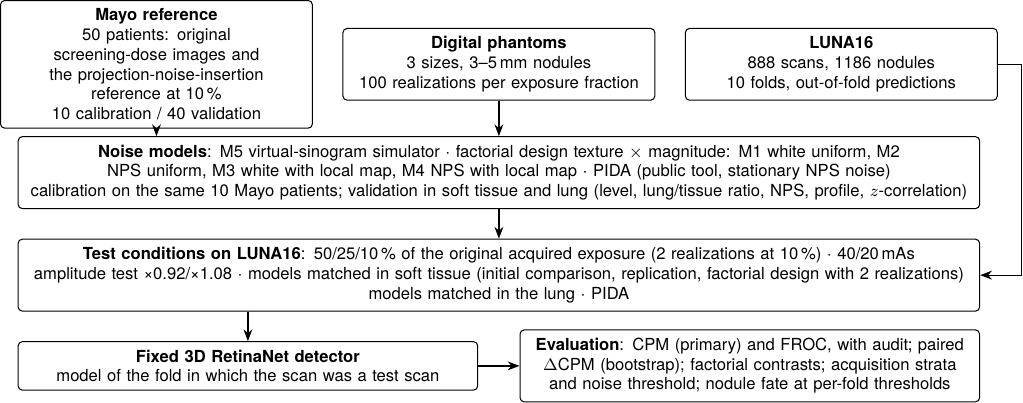}
\caption{Study protocol. The noise models are calibrated and validated against the Mayo reference and verified on
digital phantoms; they then generate the test conditions for a fixed detector, evaluated on the whole LUNA16 cohort.
M1--M4: image-domain models (white or NPS noise, with uniform amplitude or with a local variance map); M5: the
virtual-sinogram simulator; PIDA: the public augmentation with stationary NPS noise. FROC, free-response receiver operating characteristic}
\label{fig:protocol}
\end{figure}

The study is retrospective and uses only public, de-identified data. Fig.~\ref{fig:protocol} summarizes the protocol. A
virtual-sinogram simulator (M5), four image-domain noise models (M1--M4) and a public augmentation tool were calibrated
on the same 10 patients of the Mayo low-dose dataset and compared with the reference on another 40. The same models then
generated the test conditions for a fixed three-dimensional (3D) detector, evaluated on all 888 LUNA16 scans.
Table~\TabSexperiments{} of \SMone{} lists every experiment, the question it answers and its analytical status.

The analysis plan evolved during the study. The primary objective (the change in CPM, the \emph{competition performance
metric}, at 10\% of the original acquired exposure) and the hierarchy of the analyses were formalized after inspecting
the first results at 50, 25 and 10\%, so they are not prospectively registered analyses. For the later experiments, the
hypotheses, criteria or interpretation rules were written and dated before running, in the research journal and in the
headers of the analysis scripts; they are stated with each experiment below and reproduced in \SMone. The scripts
carrying the rules of the factorial design, of PIDA and of the CPM and threshold audits were committed to the private
development repository of the authors on 20 December 2026, before any of their detection results existed. No public
registration or external time-stamping was used: the archived protocol does not by itself prove when each decision was
taken.

\subsection{Data}\label{sec:data}

\textbf{LUNA16.} The cohort comprises 888 chest CT scans from LIDC-IDRI with slice thickness of at most
2.5\,mm~\cite{luna16,lidc}, downloaded from the public archive of the challenge~\cite{zenodoluna}, with no other
exclusions. The reference standard has 1186 nodules of at least 3\,mm, accepted by at least three of the four
radiologists in the two-phase LIDC-IDRI reading~\cite{lidc}, with diameters between 3.25 and 32.27\,mm (median
6.4\,mm). Lesions in the LUNA16 exclusion list were counted neither as true detections nor as false positives. The DICOM
(\emph{Digital Imaging and Communications in Medicine}) headers, obtained from the TCIA archive (\emph{The Cancer Imaging
Archive})~\cite{tcialidc}, show 662 GE scans, 148 Siemens, 73 Philips and 5 Toshiba; the tube voltage was 120\,kV for 783 of them. The tube current--time product (mAs) had
a median of 86.3\,mAs (10th--90th percentiles 37.5--307.4; range 6--464), and the nominal slice thickness ranged from
0.6 to 2.5\,mm. In all, 220 GE scans were reconstructed with the BONE kernel. A single patient (LIDC-IDRI-0332) has two
scans, which are always on the same side of every split.

\textbf{Mayo reference.} The Mayo low-dose CT dataset (chest component, CC BY 4.0 licence) contains examinations from
two manufacturers~\cite{moen2021,tciamayo}; we used the 50 patients scanned on Siemens systems, for which images
reconstructed at the original acquired exposure (``full dose'' in the collection) and at 10\% of it are available. The
chest examinations were acquired with a lung cancer screening protocol (quality reference 70\,mAs at 120\,kV; mean
volume CT dose index 6.6\,mGy), at twice the dose of the National Lung Screening Trial~\cite{moen2021}: the original Mayo image is already a screening-dose image, so its 10\% is a fraction of a screening exposure. All validation images were reconstructed with the same kernel (B50f, 1.5\,mm). The 10\% images come from noise insertion into the projection data (after preprocessing and log
transform)~\cite{yu2012,moen2021}; they are not a second acquisition. We therefore distinguish the original screening-dose images, acquired; the projection-noise-insertion reference at 10\%
of the original acquired exposure, produced by the authors of the collection from the acquired projections; and our
images, simulated from reconstructed images. The fraction $f$ scales the tube current--time product; the mAs value is
not a measure of patient dose. The collections were assembled and de-identified by their creators, with the ethical approvals
described in the original publications~\cite{lidc,moen2021}. The patients were split once, before any analysis (sorted identifiers, every fifth): 10 for calibration and 40
for validation. For each patient, 48 consecutive central slices were analysed.

\subsection{Virtual-sinogram simulator (M5)}\label{sec:simulator}

The simulator belongs to the virtual-sinogram family~\cite{kim2014,alsaihati2025}, is implemented in PyTorch and
processes each axial slice on the native grid of the scan, before the detector resampling; every step is detailed in
\SMone. The image, converted to linear attenuation coefficients ($\mu_w=0.0192$\,mm$^{-1}$), is reprojected in an
equiangular fan-beam geometry (1152 projections over $2\pi$, 736 channels, source--isocentre distance 595\,mm, 500\,mm
field of view). The original image already contains the noise of the original acquired exposure, so only the
\emph{additional} noise needed to reach the exposure fraction $f$ is added to each line integral $p(\beta,\gamma)$~\cite{yu2012,zeng2015}: a
zero-mean Gaussian with variance
\begin{equation}
\mathrm{Var}[\Delta p(\beta,\gamma)]=\Bigl(\frac{1}{f}-1\Bigr)\frac{e^{p}}{N_0}+
\sigma_e^2\Bigl(\frac{1}{f^2}-1\Bigr)\frac{e^{2p}}{N_0^2},
\label{eq:var}
\end{equation}
where $N_0=I_0\,b(\gamma)\,w(\beta)$, $b(\gamma)=\exp[-6(\gamma/\gamma_\mathrm{max})^2]$ is the profile of the bowtie
filter, $\sigma_e^2=4.14$\,(counts)$^2$ is the variance of the electronic noise and $w(\beta)$ is the angular tube
current modulation, whose strength was set to zero by calibration ($w\equiv1$). Like the insertion method of the Mayo
reference~\cite{yu2012,moen2021}, the model uses the Gaussian approximation after the log transform instead of sampling
photon counts. The incident flux $I_0$ is estimated on each slice by comparing the robust noise of the image
($1.4826\cdot\mathrm{MAD}$ of a high-frequency residual, in a soft-tissue mask of $-150$ to 150\,HU) with that of a
quantum-noise image simulated at a reference flux; the estimate assumes that the noise of the original image is quantum
noise. Only
the noise sinogram is reconstructed, by fan-beam filtered backprojection, and added to the image. Its texture is adapted
to the scan by a radial frequency gain derived from the NPS of the scan ($\mathrm{NPS}_\mathrm{scan}$, measured on the
difference of adjacent slices), which models M2 and M4 also use. The noise is correlated along $z$ by a Gaussian kernel
defined in slices ($\sigma_z=0.624$ slices, that is 0.936\,mm at the 1.5\,mm slice-centre spacing of the Mayo calibration images and 0.374--1.560\,mm at spacings of 0.6--2.5\,mm), the result is clipped at $-1024$\,HU (for the few scans with stored values below it, at their minimum; \SMone), and each realization has a fixed seed derived from the series identifier
and the condition.

\textbf{Calibration.} The bowtie strength, the tube current modulation, the electronic noise, the noise domain (log or
counts), $\sigma_z$ and the NPS frequency correction were calibrated only on the 10 calibration patients, with a
residual error of $-1.2\%$ on the tissue noise.

\subsection{Image-domain noise models (M1--M4) and the public tool (PIDA)}\label{sec:imagemodels}

\textbf{Construction of the models.} Models M1--M4 are our implementations. On each scan and realization, they start
from the same white Gaussian field $w$: M1~$=w$ (white, uniform amplitude); M2~$=F_\mathrm{NPS}*w$ (filtered with the
square root of $\mathrm{NPS}_\mathrm{scan}$, uniform amplitude); M3~$=w\cdot h$ (white, with a local map); M4~$=
(F_\mathrm{NPS}*w)\cdot h$ (NPS, with a local map). ``White'' refers to the texture in the axial plane: like all
models, M1 and M3 are then correlated along $z$. M2 follows the spirit of the Divel--Pelc method~\cite{divel2020} but
does not reproduce it: it uses neither a local NPS nor a variance map. Each model is scaled per slice, with the same
robust estimator as the simulator, to the target noise in soft tissue (equal noise therefore means equal for this
high-frequency estimator, not equal ordinary standard deviation; Section~\ref{sec:agreement}), and receives the same
correlation along $z$ and
the same clipping at $-1024$\,HU as the simulator. The local map is
$h(\mathbf{x})=\sqrt{v(\mathbf{x})/\mathrm{median}_\text{tissue}(v)}$, where $v$ is the diagonal approximation of the
noise covariance of filtered backprojection, computed on each scan from Eq.~(\ref{eq:var}) with the same geometry,
bowtie and $I_0$ as the simulator (derivation in \SMone); the absolute amplitude comes from the scaling in tissue. The map comes from the same virtual geometry as the simulator, so M3 and M4 are not independent of M5. In the
Mayo validation, each model received a single amplitude gain, fitted on the tissue noise of the same 10 calibration
patients (M1 1.158; M2 1.144; M3 1.098; M4 1.081).

\textbf{PIDA.} As an external benchmark we used the public NPS noise augmentation of Mostofa and
colleagues~\cite{mostofa2026}, in the
\texttt{NPSNoise} implementation of the DICaugment 1.0.7 package~\cite{dicaugment}, called here PIDA
(\emph{physics-informed data augmentation}). PIDA generates a single 2D field with the radial NPS of the kernel read from
the DICOM header (79 LUNA16 scans without an equivalent among its 26 kernels received the \texttt{standard} kernel),
repeats it on all slices, has stationary amplitude, does not clip at $-1024$\,HU and truncates the values to integers
(audit of the code in \SMone). We used global PIDA, with the amplitude matched to
the tissue noise (plus a gain of 1.018 fitted on the calibration patients), and lung-matched PIDA, with the amplitude
matched to the lung noise of the simulator. PIDA was designed for augmentation at training; we use it outside that
purpose, as a public benchmark, and evaluate this implementation in this configuration, not NPS methods in general.

\subsection{Verification, validation and definition of the regions}\label{sec:validation}

\textbf{Digital phantoms (verification).} Elliptical phantoms of three sizes, with homogeneous lung regions and
nodules of 3, 4 and 5\,mm, were also ``scanned'' directly at the reduced exposure with the same physical model, as
ground truth. Seven implementation tests, with criteria fixed before running, checked the code. In the phantom study, 100
realizations per exposure fraction (50, 25, 10\%) gave the noise error in tissue and in the lung, the two-dimensional (2D) NPS
correlation, the correlation along $z$ and the contrast-to-noise ratio (CNR) of the nodules; the criterion fixed before was an
absolute error of the tissue noise of at most 5\%. A second study added an arm in which the simulator received the true $I_0$. The phantoms verify the implementation
against the assumed physical model; they do not prove physical realism.

\textbf{Mayo reference (validation).} On the 40 validation patients we compared the added noise (the 10\% image minus
the original screening-dose image) of the reference and of each model. The regions were defined on the original image
smoothed
with a 2-pixel Gaussian: soft tissue between $-150$ and 150\,HU, with the mask eroded by 4 pixels, and lung between
$-950$ and $-600$\,HU, eroded by 3 pixels, which excludes the vessels, the walls and the partial-volume edges; only
slices with more than 400 pixels in the region were used. The noise of a region is the standard deviation of the noise
image in the region, with the median over the 48 slices. The indicators were the noise error in tissue and in the lung
(median over patients, with a bootstrap confidence interval, and the Bland--Altman limits of agreement), the ratio of
lung to soft-tissue noise (RNR), the NPS measured according to TG-233~\cite{tg233} (median and mean frequency, 2D NPS
correlation), the radial noise profile, the correlation along $z$ and the mean shift in HU. The criteria fixed before for
the simulator were a median tissue noise error of at most 10\% in absolute value, an error of the NPS mean frequency of
at most 5\% and an HU shift of at most 5\,HU; equivalence of the mean log ratio was tested by two one-sided tests
(TOST), with a margin of $\pm10\%$. For M1--M4 and PIDA, the comparison was descriptive. Descriptive metrics of the NPS shape, added after the validation, are defined in \SMone.

\textbf{Sensitivity to the region masks.} With a rule fixed before running, we repeated the Mayo comparison, without detector inference, for 30 mask configurations: the reference definition,
26 variants that change one parameter at a time and three combinations (full list in \SMone). The rule required, in every configuration, a median RNR error of at least $+10\%$ for M1 and M2 (C1),
a median RNR error within $\pm10\%$ for M3, M4 and M5 (C2), and a gap of at least 10 percentage points between the
smaller of M1 and M2 and the larger of M3 and M4 (C3). This analysis concerns the noise measurement, not detection.

\textbf{Noise along the processing chain.} With a protocol and a scan selection fixed before running, and without
detector inference, we measured the added noise at four stages: as generated (G), after the floor at $-1024$\,HU (F),
after the resampling of the detector (R) and after its $[-1024, 300]$\,HU window, that is, at the detector input (D, in
HU equivalents). At each stage the original image, passed through the same operations, was subtracted. The audit covered
the 40 Mayo patients (errors against the reference) and 182 LUNA16 scans selected by stratum (82 of the 593 scans with
simulated noise of at most 150\,HU and 100 of the other 295, 50 of them BONE; errors against the simulator). It reused the
noise fields and gains of the main experiments and reproduced their values. All indicators are in \SMone.

\subsection{Detector and evaluation}\label{sec:detector}

The detector is a 3D RetinaNet with a ResNet-50 backbone and a feature pyramid~\cite{retinanet}, implemented in MONAI
(\emph{Medical Open Network for Artificial Intelligence})~\cite{monai}, with binary cross-entropy on sampled anchors
instead of the focal loss; the full configuration is given in \SMone, Table~\TabSdetector. The training augmentations
were applied after the intensity window ($[-1024, 300]$\,HU mapped to $[0, 1]$) and after the spatial augmentations
(zoom, flips and rotations). Two of them act on the noise. With probability 0.1, white Gaussian noise was added,
independent for every voxel of the 3D training patch on the resampled grid, with a standard deviation drawn uniformly
between 0 and 0.1 of the normalized scale for each application (0 to about 132\,HU); with probability 0.1, the patch was smoothed with a Gaussian of 0.5--1.0 voxels on each axis.  This training may make the detector more tolerant to white noise; its
effect was not isolated, since no detector was trained without it. The detector was trained by
cross-validation on the 10 official LUNA16 subsets (folds), and each scan was processed by the model of the fold in
which it was a test scan (out-of-fold predictions). Each fold had an internal validation set (27 scans with nodules and
13 without, from the other nine subsets), used only to choose the epoch; an audit confirmed that these scans do not overlap with the training or test scans of the fold. The same
weights were used in all experiments. The pooled out-of-fold CPM on the original scans was 0.925 (95\% confidence
interval [CI] 0.909--0.939). Four detector configurations (v1--v4) were compared on the same test folds before any
low-dose result existed; this selection can make the baseline CPM slightly optimistic, and an effect on the paired
differences cannot be excluded.

\textbf{Main metric.} CPM is the mean sensitivity at 1/8, 1/4, 1/2, 1, 2, 4 and 8 false positives per scan, with the
LUNA16 matching rule (candidate centre within the nodule radius)~\cite{luna16}; our implementation reproduces the
official script for all conditions. CPM is computed across multiple operating points and does not require the selection
of a single operating threshold; the candidate list itself depends, however, on the minimum score and on the maximum
number of candidates kept per scan (below). As in the official script, the sensitivity beyond the last point reached is held constant. Because the detector keeps at
most 100 candidates per scan, with a score of at least 0.02, 10 of the 26 conditions do not reach 8 false positives per
scan, whereas the 4-false-positive point was always reached. Following a rule fixed before, we recomputed the 12 main
comparisons with a CPM restricted to 1/8--4 false positives: none changed its sign or conclusion (\SMone).

\textbf{Operational analysis at nodule level.} Nodule-level outcomes (kept, lost, recovered, missed) require an operating
threshold. The main operational analysis uses one threshold per fold, estimated on the internal set of the fold for 1
false positive per scan at the original exposure (thresholds 0.25--0.67; on the original scans, sensitivity 0.9452 at 1.03
false positives per scan). A common threshold of 0.4312, which gives 1 false positive per scan on the 400 pooled internal validation scans and is
not strictly independent of each test scan, is used only in supplementary analyses.

\subsection{Experiments on LUNA16}\label{sec:experiments}

All conditions went through the same processing chain: noise on the native grid, detector preprocessing, out-of-fold model
of the scan.

\textbf{Exposure reduction.} Each scan was simulated at 50, 25 and 10\% of its own original acquired exposure, and
the 10\% condition was
repeated with another seed. The fixed-exposure conditions set the target exposure $T$ to 40 and 20\,mAs
($f=T/\mathrm{mAs}$); scans already below the target were left unchanged (115 at 40\,mAs and one at 20\,mAs). The
amplitude test scaled exactly the 10\% noise on each scan so that the total tissue noise was 0.92 and 1.08 times the
initial one, the size of the error measured on Mayo.

\textbf{The 150\,HU stratum.} The simulated noise of a scan at 10\% is the \emph{total} soft-tissue noise of the
simulated image (natural plus added), measured with the robust estimator of the simulator, median over slices. The main
stratum of the comparisons between models comprises the 593 scans (870 nodules) with at most 150\,HU; the other 295
scans have 316 nodules. The threshold was chosen after inspecting the first losses and has no physical justification:
the stratum is defined for the analysis, not as a domain in which the simulator would be physically validated. It was fixed before the replication, and the dependence of the results on it was assessed at 100, 125, 175 and 200\,HU.

\textbf{Noise model (H1).} In the tissue-matched comparison, M1 and M2 received on each scan an exposure factor
$f'=\sigma_0^2/\sigma_{10}^2$ (median 0.093), so that their total soft-tissue noise equalled that of the simulator at
10\%. This comparison was designed after the 50/25/10\% results and is exploratory. Its replication used new seeds for M1 and M2 and compared them with the second realization of the simulator. The main criterion, fixed before running: in the $\le150$\,HU stratum, the CPM difference between
M2 and the simulator is negative, with the upper limit of the 95\% CI below zero; the secondary criterion applied the
same condition to all scans; M1 was reported descriptively.

\textbf{Lung matching and local map (H2).} Lung matching scaled exactly the noise of the tissue-matched comparison on
each scan so that the lung noise (Mayo lung mask) equalled that of the simulator. The quantity of interest was the CPM
difference from the simulator in the $\le150$\,HU stratum, also expressed as the fraction $R$ of the difference obtained
with tissue matching. The rule fixed before had four outcomes: M2 remains more harmful ($R\ge0.5$, CI below zero), the difference shrinks
considerably ($R<0.5$, CI below zero), the 95\% CI includes zero, or the direction reverses. M4 was then run on all
scans with a single realization, compared with realization 1 of the simulator, with the same quantity and rule.

\textbf{Factorial design (H2).} To separate the effect of the local map from that of texture, M1--M4 were generated from
the same random field on each scan, with two independent realizations (new seeds), and compared with realizations 1 and
2 of the simulator. Denoting by $C_j$ the CPM of model $M_j$, the contrasts were: the effect of the local map,
$A_\mathrm{white}=C_3-C_1$ and $A_\mathrm{NPS}=C_4-C_2$; the effect of texture, $T_\mathrm{unif}=C_2-C_1$ and
$T_\mathrm{local}=C_4-C_3$; the interaction $\Gamma=A_\mathrm{NPS}-A_\mathrm{white}$. The rule, fixed before running (but
after the initial comparison and M4 were known, hence a replication with a common field, not an independent discovery):
the main contrast is $A_\mathrm{NPS}$ in the $\le150$\,HU stratum; if its 95\% CI is above zero, the hypothesis that
regional amplitude explains the effect is supported, and if it includes zero, it is not. For $T_\mathrm{local}$, a CI including zero, together with $|T_\mathrm{local}|<|A_\mathrm{NPS}|$, would have allowed the
statement that texture no longer matters once the regional amplitude is correct. This rule was recorded before running the experiment. However, a CI including zero would not establish the absence of a texture effect or statistical equivalence. The rule did not lead to that statement
(Section~\ref{sec:h2}). $\Gamma$ and the differences from the simulator were descriptive.

\textbf{PIDA, clipping audit and strata.} Global and lung-matched PIDA were run on all scans at 10\%, with a descriptive
rule fixed before. The clipping audit (realization 1) compared the noise added in the lung before and after clipping at $-1024$\,HU. The losses were also decomposed by kernel (BONE versus the others) and by simulated noise ($\le150$ versus $>150$\,HU),
with no scan excluded.

\subsection{Statistical analysis}\label{sec:stats}

Differences between conditions were estimated by a paired bootstrap with 2000 replicates: at each replicate the same
units are drawn for both conditions and the whole FROC curve is recomputed, so that the nodules of the same scan stay
together. In the initial experiments (exposure, tissue matching, replication, lung matching, local map with one realization,
strata), the resampling unit was the scan; in the later analyses (factorial design, PIDA, stratum threshold,
FROC audit), the unit was the patient (887 patients for 888 scans), with the same draws for all conditions of a stratum.
Recomputing all initial intervals with the patient as unit changed the limits by at most 0.0006. For the fraction of the difference recovered by the local map, $R=(C_4-C_2)/(C_5-C_2)$ with the means
over the two realizations, we used 5000 patient-level replicates, with the same patients for all models and the whole
FROC curve recomputed for each. Interactions between strata were expressed uniformly, as the CPM change in the risk stratum minus the
change in the remaining scans. Nodule-level models used robust standard errors clustered by scan.

The fixed sequence of the comparisons at 50\% and 25\% (first 50\%, then 25\%) was set retrospectively, after the
initial results had been inspected; since the interval at 50\% included zero, the sequence stopped, and the 25\% result is
reported descriptively. The other paired comparisons are
reported with 95\% CIs, without correction for multiple comparisons, and the exploratory ones do not support
confirmatory claims. We performed no formal equivalence test on the CPM differences. No sample size was calculated. The intervals reflect the sampling of
scans or patients, not the variability of detector training.

\subsection{Software, reproducibility and use of AI tools}\label{sec:software}

The simulator and the analyses were implemented in PyTorch; the detector used MONAI 1.7.dev2640 (development version,
\texttt{monai-weekly}) and PyTorch 2.14.1, on NVIDIA A100 GPUs; the full list of dependencies is in the repository.
 Reporting follows the CLAIM 2024
checklist (\emph{Checklist for Artificial Intelligence in Medical Imaging})~\cite{claim2024} (\SMtwo). \ESM{The code of the simulator, of the noise models and of the analyses, the result files and the scripts
that produce the figures are available at \coderepo{} (MIT licence); Supplementary Materials~1 and~2 are
ancillary files of this preprint; the trained weights of the detector are not included. }{}A large language model (Claude, Anthropic) was
used as an assistant for writing the analysis and figure code, for checking the numbers against the result files and
for drafting the first version of the text; the study design, the methodological decisions and the interpretation are
the authors', all code was run and checked by the authors, every number comes from the result files, and the authors
take full responsibility for the content.

\section{Results}\label{sec:results}

\subsection{Agreement of the noise models with the references}\label{sec:agreement}

On the 40 Mayo validation patients, the simulator met the pre-specified aggregate criteria. In the initial validation,
the median tissue noise error at 10\% was $-7.7\%$ (95\% CI $-9.5$ to $-4.1\%$), and the mean log ratio was equivalent
within the $\pm10\%$ margin (TOST, 90\% CI $-6.4$ to $-1.9\%$). At patient level the agreement was wider: the
Bland--Altman limits were $-19.8$ and $+14.4\%$, and 23 of the 40 patients fell within $\pm10\%$. The texture matched
closely (median error of the NPS mean frequency $-2.2\%$; median correlation of the NPS curves 0.975), and the HU shift
stayed below 2\,HU in tissue and in the lung. At 50 and 25\% there is no measured reference.

\begin{figure}[htbp]\centering
\includegraphics[width=\linewidth]{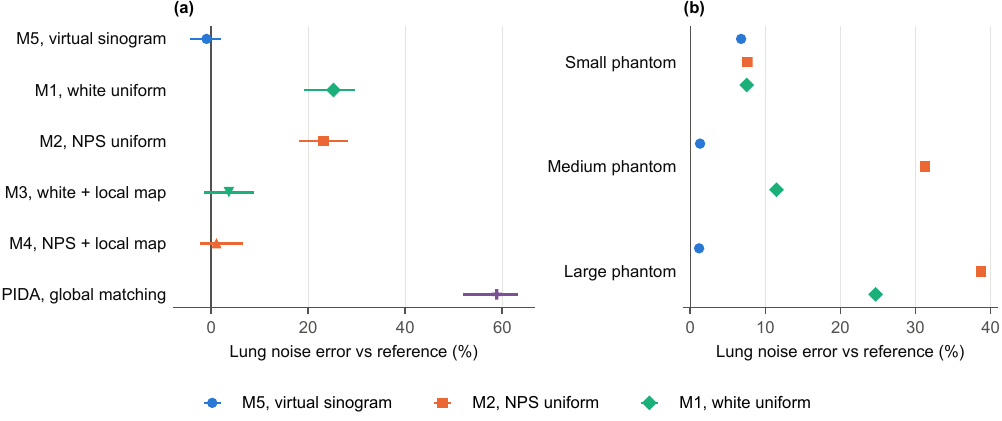}
\caption{Lung noise error relative to the reference. (a) 40 Mayo patients not used for calibration (median and 95\% CI);
all models were calibrated on the same 10 patients. (b) Digital phantoms at 10\% of the original exposure, with direct acquisition at that exposure as ground
truth: mean error over 100 realizations, with the 95\% percentile bootstrap CI of this mean (2000 resamples of the
realizations); the CIs, at most $\pm0.3$ percentage points, are narrower than the markers. On the small phantom the simulator did not meet
the pre-specified criterion. PIDA: matched in tissue}
\label{fig:lung}
\end{figure}

\begin{figure}[htbp]\centering
\includegraphics[width=\linewidth]{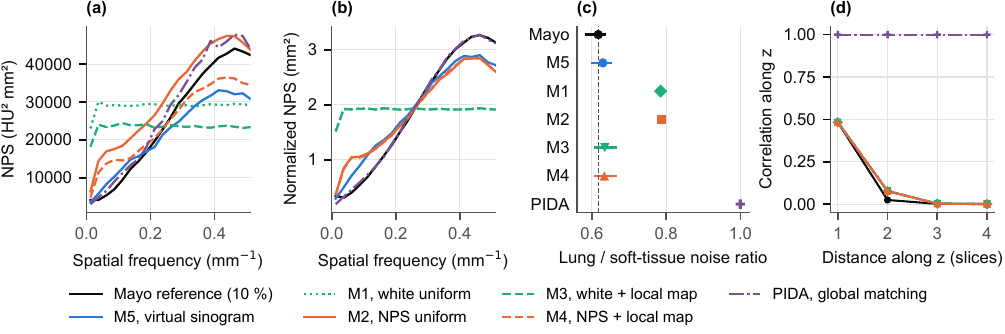}
\caption{Texture and regional amplitude of the noise on the 40 Mayo validation patients. (a) Absolute radial NPS and
(b) normalized radial NPS, in $64\times64$-pixel regions inside the body (medians over 38 patients; two patients have no
valid NPS regions); (c) ratio of lung to soft-tissue noise (median and interquartile range); (d) correlation of the noise
along $z$ at lags 1--4. }
\label{fig:nps}
\end{figure}

The main difference between the models appeared in the lung (Table~\ref{tab:mayo}, Fig.~\ref{fig:lung}a). Lung noise agreement was evaluated descriptively and was not part of the original pre-specified simulator acceptance criteria. The
simulator reproduced the lung noise of the reference (median error $-0.9\%$; 80\% of patients within $\pm10\%$), whereas the
uniform-amplitude models, calibrated on the same patients, overestimated it by 25.2\% (M1) and 23.2\% (M2), each with a
single patient out of 40 within $\pm10\%$ (all after clipping at $-1024$\,HU).
 The local map brought the image-domain models close to the reference in the
lung ($+3.7\%$ for M3, $+1.1\%$ for M4) and their lung-to-tissue ratio (0.635, 0.633) close to that of the reference
(0.617) and of the simulator (0.630), unlike M1 and M2 (0.785, 0.787). Models with the same NPS filter had close normalized NPS curves (2D NPS correlation 0.86 for the simulator, 0.61 for M2
and M4, about zero for white noise), although the local map, clipping and the correlation along $z$ can also change the
texture. The pre-specified criterion on the NPS mean frequency was met, but it is not sufficient for spectral agreement:
white noise, with an error of $-4.8\%$, would also have met it. The shape of the radial curves does separate the models
(Fig.~\ref{fig:nps}; all metrics in \SMone): in medians over the 38 patients with valid NPS regions, they correlated with
the reference at 0.98 for the simulator, M2 and M4, but at 0.22 and 0.21 for M1 and M3. The absolute NPS of the simulator
lay below that of the reference (Fig.~\ref{fig:nps}a); in these regions its integral was 0.77 of that of the reference,
whereas its peak after normalization was 0.94, so the gap reflects mainly less noise power, and less of a different
shape. M2 and M4 had an excess of power below 0.1\,mm$^{-1}$ (8.3 versus 4.0\% of the radial curve), to which residual
anatomy in the difference of adjacent slices may contribute. In soft tissue, all image-domain models were slightly closer
to the reference than the simulator.

PIDA could not reproduce both regions at once, since its noise is stationary (ratio 0.999). Matched in tissue (error
$-6.1\%$), it put 58.9\% more noise in the lung than the reference; matched in the lung (error $-1.2\%$), it left the
tissue 39.8\% below the reference. PIDA does not clip at $-1024$\,HU, so its lung values in Table~\ref{tab:mayo} are not
directly comparable with those of M1--M5; Table~\ref{tab:stages} compares them stage by stage.

\begin{table}[htbp]
\caption{Agreement with the Mayo reference at 10\% on 40 patients not used for calibration (medians over patients;
bootstrap 95\% CI in parentheses). M1--M5 are measured after clipping at $-1024$\,HU; PIDA does not clip}
\label{tab:mayo}
\scriptsize\setlength{\tabcolsep}{2pt}
\begin{tabularx}{\linewidth}{@{}>{\raggedright\arraybackslash}p{3.0cm} C C C C C C C@{}}
\toprule
 & M5, simu\-lator\textsuperscript{a} & M1, white uniform & M2, NPS uniform & M3, white + map & M4, NPS + map & Global PIDA
 & Lung-matched PIDA \\
\midrule
Tissue noise error (\%) & $-7.6$ ($-9.7$; $-4.2$) & $-3.4$ ($-7.3$; $+2.3$) & $-5.3$ ($-8.5$; $+2.3$) & $-3.4$
($-7.1$; $+0.7$) & $-5.2$ ($-8.6$; $-0.9$) & $-6.1$ ($-8.2$; $-2.6$) & $-39.8$ ($-43.3$; $-36.8$) \\
Lung noise error (\%) & $-0.9$ ($-4.3$; $+2.1$) & $+25.2$ ($+19.1$; $+29.6$) & $+23.2$ ($+18.0$; $+28.2$) &
$+3.7$ ($-1.4$; $+8.9$) & $+1.1$ ($-2.2$; $+6.5$) & $+58.9$ ($+51.8$; $+63.1$) & $-1.2$ ($-4.5$; $+1.8$) \\
Patients within $\pm10\%$, tissue / lung (\%) & 57.5 / 80.0 & 57.5 / 2.5 & 57.5 / 2.5 & 72.5 / 70.0 & 60.0 / 75.0 &
70.0 / 0.0 & 0.0 / 80.0 \\
Lung/tissue ratio (RNR; Mayo 0.617) & 0.630 & 0.785 & 0.787 & 0.635 & 0.633 & 0.999 & 0.999 \\
2D NPS correlation with the reference & 0.859 & 0.006 & 0.615 & 0.003 & 0.611 & 0.451 & 0.451 \\
NPS mean frequency error (\%) & $-2.4$ & $-4.8$ & $-3.3$ & $-4.8$ & $-3.3$ & $-0.7$ & $-0.7$ \\
Correlation along $z$, lag 1 / 2 (Mayo 0.484 / 0.025) & 0.483 / 0.077 & 0.483 / 0.077 & 0.483 / 0.077 & 0.483 / 0.077 &
0.483 / 0.077 & 1.000 / 1.000 & 1.000 / 1.000 \\
Lung HU shift relative to the reference & $-1.7$ & $+11.0$ & $+9.6$ & $-1.7$ & $-2.3$ & ---\textsuperscript{b} &
---\textsuperscript{b} \\
\botrule
\end{tabularx}
\par\smallskip{\scriptsize \textsuperscript{a} Values from the common run of the models; the initial validation of the
simulator, with the pre-specified criteria, is described in the text. \textsuperscript{b} Not computed in the PIDA
comparison}
\end{table}

\begin{figure}[htbp]\centering
\includegraphics[width=\linewidth]{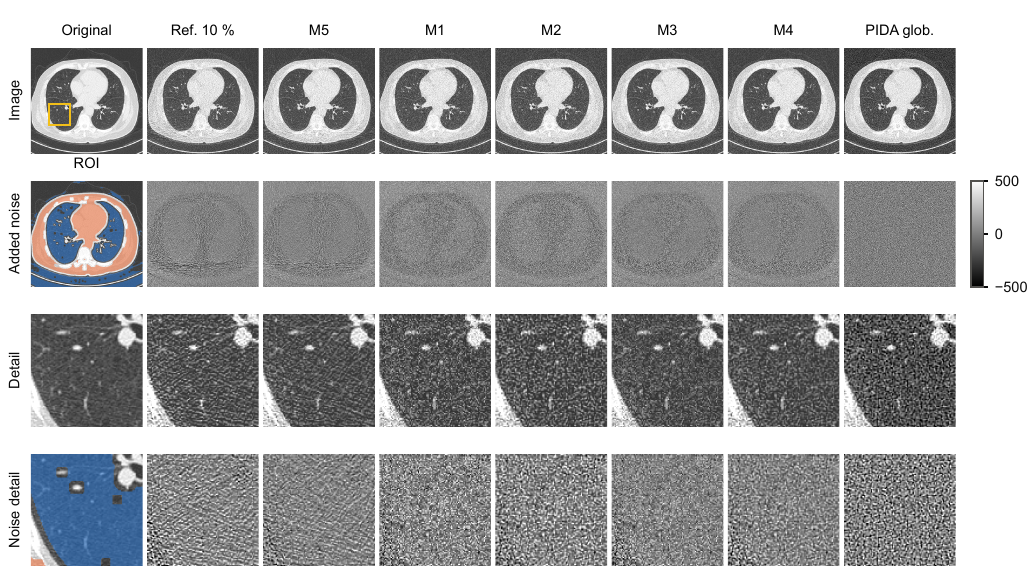}
\caption{The same slice for a Mayo validation patient (C099), chosen by the rule fixed before. Top row: the original
screening-dose image, the projection-noise-insertion reference at 10\% of the original acquired exposure and the
simulated images, in the same lung window ($-1350$ to 150\,HU). Second row: the measurement regions (first column; orange: soft tissue; blue: lung) and the noise added relative to the
original image, on the same scale for all models ($\pm500$\,HU). Third and bottom rows: a 64\,mm detail of the lung
(yellow square, centred on the centroid of the lung mask in the left half of the image) and its added noise, on the same
scales. The slice was chosen by the noise rule, not for a lesion. Ref. 10\%: the projection-noise-insertion reference;
Glob. PIDA: tissue-matched PIDA}
\label{fig:ct}
\end{figure}

Fig.~\ref{fig:ct} shows the same slice for all models, for a patient chosen by a rule fixed before visual inspection (the
lung-to-tissue ratio of the reference closest to the median of the 40 patients; 0.616 versus 0.617).

\textbf{Sensitivity to the region masks.} The pre-specified rule was not met in every configuration: 28 of the 30
configurations satisfied C1--C3, and two failed C2 only. Both narrow the soft-tissue region (a tissue window of 0..100\,HU, and only the pixels with the lowest gradients), and
M3, M4 and M5 moved up together in them, M3 and M4 to at most $+11.7\%$. The separation between the models held in all 30
configurations: the median RNR error was $+26.5$ to $+37.1\%$ for M1 and M2 and $-5.4$ to $+11.7\%$ for M3--M5, with a gap
of at least 15.0 percentage points, and $+56.2$ to $+72.5\%$ for global PIDA. The order within M3--M5, or between M1 and
M2, changed in 20 of the 30 configurations. By the rule fixed before, the agreement of M3 and M4 within 10\% is therefore not stable in every
configuration, whereas the separation between uniform amplitude and local or projection-domain amplitude is.

On the digital phantoms (Fig.~\ref{fig:lung}b; \SMone), the simulator reproduced direct low-dose acquisition with an
error of at most 1.1\% in tissue and 1.3\% in the lung for the medium and large phantoms, kept the CNR of their nodules
between $-3.4$ and $+2.2\%$, and left the images unchanged at the original exposure ($f=1$). On the medium and large phantoms, the
uniform models overestimated the lung noise by 18--39\% (M2) and 7--25\% (M1). The small phantom did not meet the
pre-specified criterion ($+5.3\%$ at 25\% and $+6.5\%$ at 10\%), and on it the lung error of the simulator was
comparable with that of the uniform models (at 10\%, $+6.8\%$ versus $+7.6\%$ for M2 and $+7.5\%$ for M1), so this
phantom does not support the advantage of the simulator. The spread of the simulated noise between realizations was 1.3--1.9 times that of direct acquisition. Giving the
simulator the true $I_0$ met the criterion in all six combinations of the medium and large phantoms and reduced the error
of the small phantom at 10\% from $+6.5$ to $+0.3\%$, so both effects come mainly from estimating $I_0$ on a single noisy scan, although some excess spread remained on the small phantom (\SMone).

\textbf{From the generated noise to the detector input.} Table~\ref{tab:stages} follows the noise along the chain. On
Mayo, the noise generated by the uniform models exceeded the lung noise of the reference by 57.5\% (M1) and 55.9\% (M2),
close to the 58.9\% of PIDA; the floor at $-1024$\,HU lowered this to 25.2 and 23.2\%. Most of the gap between PIDA and
the uniform models in Table~\ref{tab:mayo} therefore comes from the floor, which PIDA lacks. The floor also mattered for
the simulator: its lung noise was 23.3\% above the reference before the floor and 0.9\% below it after. The noise of the
reference already carries the signature of a lower bound (in the lung, mean $+30.5$\,HU and skewness 0.84, versus
$+28.1$\,HU and 0.91 for the simulator after the floor), and its unclipped version is not available, so only the values
after the floor compare like with like. The lung agreement of the simulator is thus a property of the whole chain, floor
included, not of the generated noise alone. The excess of M2 over the simulator did not come from the floor (ratio of
the median lung noise 1.30 before and 1.28 after it), and the separation between the models persisted at the detector input:
$+20.0$ and $+23.6\%$ for M1 and M2, versus $-2.0$, $-0.5$ and $+3.6\%$ for M5, M3 and M4.

\begin{table}[htbp]
\caption{Regional noise along the processing chain at 10\% of the original acquired exposure (medians over patients or
scans). G: noise as generated; F: after the floor at $-1024$\,HU (none for PIDA); R: after the detector resampling; D: at
the detector input, after the $[-1024, 300]$\,HU window. Ordinary standard deviation of the added noise. The Mayo
reference is available only as distributed, so its G and F are the same image. The LUNA16 scans are a stratified subset
fixed before running, and the medians are not weighted to the whole cohort}
\label{tab:stages}
\scriptsize\setlength{\tabcolsep}{3pt}
\begin{tabularx}{\linewidth}{@{}>{\raggedright\arraybackslash}p{3.0cm} C C C C C C C C@{}}
\toprule
 & \multicolumn{4}{c}{Lung/tissue noise ratio} & \multicolumn{4}{c}{Lung noise error (\%)} \\
\cmidrule(lr){2-5}\cmidrule(l){6-9}
Model & G & F & R & D & G & F & R & D \\
\midrule
\multicolumn{9}{@{}l}{\emph{Mayo, 40 patients; lung error against the reference}} \\
Mayo reference & $0.617$ & $0.617$ & $0.622$ & $0.650$ & --- & --- & --- & --- \\
M5, simulator & $0.786$ & $0.630$ & $0.621$ & $0.649$ & $+23.3$ & $-0.9$ & $-2.0$ & $-2.0$ \\
M1, white uniform & $1.000$ & $0.785$ & $0.781$ & $0.805$ & $+57.5$ & $+25.2$ & $+20.4$ & $+20.0$ \\
M2, NPS uniform & $1.000$ & $0.787$ & $0.779$ & $0.803$ & $+55.9$ & $+23.2$ & $+24.0$ & $+23.6$ \\
M3, white + map & $0.786$ & $0.635$ & $0.639$ & $0.666$ & $+28.8$ & $+3.7$ & $+0.1$ & $-0.5$ \\
M4, NPS + map & $0.785$ & $0.633$ & $0.632$ & $0.662$ & $+26.5$ & $+1.1$ & $+3.6$ & $+3.6$ \\
Global PIDA & $0.999$ & $0.999$ & $1.001$ & $0.861$ & $+58.9$ & $+58.9$ & $+69.5$ & $+39.2$ \\
\midrule
\multicolumn{9}{@{}l}{\emph{LUNA16, noise $\le150$\,HU, 82 scans; lung error against M5}} \\
M5, simulator & $0.705$ & $0.678$ & $0.670$ & $0.677$ & --- & --- & --- & --- \\
M1, white uniform & $1.001$ & $0.961$ & $0.971$ & $0.970$ & $+22.9$ & $+21.3$ & $+6.2$ & $+6.2$ \\
M2, NPS uniform & $1.000$ & $0.948$ & $0.950$ & $0.951$ & $+41.0$ & $+37.3$ & $+40.7$ & $+40.7$ \\
M3, white + map & $0.713$ & $0.688$ & $0.694$ & $0.696$ & $-7.9$ & $-7.6$ & $-18.5$ & $-18.5$ \\
M4, NPS + map & $0.712$ & $0.685$ & $0.687$ & $0.689$ & $+3.0$ & $+2.8$ & $+4.9$ & $+4.9$ \\
Global PIDA & $1.000$ & $1.000$ & $1.000$ & $0.974$ & $+32.5$ & $+37.6$ & $+39.3$ & $+35.2$ \\
\midrule
\multicolumn{9}{@{}l}{\emph{LUNA16, noise $>150$\,HU, 100 scans; lung error against M5}} \\
M5, simulator & $0.666$ & $0.560$ & $0.562$ & $0.608$ & --- & --- & --- & --- \\
M1, white uniform & $1.001$ & $0.800$ & $0.800$ & $0.845$ & $+40.5$ & $+32.5$ & $+36.4$ & $+36.0$ \\
M2, NPS uniform & $1.001$ & $0.794$ & $0.791$ & $0.844$ & $+40.5$ & $+31.9$ & $+37.2$ & $+37.0$ \\
M3, white + map & $0.667$ & $0.558$ & $0.563$ & $0.614$ & $+1.2$ & $+0.7$ & $+2.6$ & $+2.7$ \\
M4, NPS + map & $0.667$ & $0.555$ & $0.560$ & $0.615$ & $+0.5$ & $+0.6$ & $+3.2$ & $+3.2$ \\
Global PIDA & $0.999$ & $0.999$ & $0.999$ & $0.883$ & $+38.8$ & $+65.9$ & $+64.5$ & $+38.8$ \\
\botrule
\end{tabularx}
\end{table}

On LUNA16, the models were matched in soft tissue with the robust estimator of the simulator: in the factorial design,
their tissue noise was, in median, between 1.003 and 1.009 of the common target, and the lung-to-tissue ratio of the
generated noise was 1.000 for M1 and M2 and 0.694 for M3 and M4. In the $\le150$\,HU stratum, the lung excess of M2 over
the simulator reached the detector almost unchanged ($+41.0\%$ as generated, $+40.7\%$ at the input), and M4 stayed close
to the simulator ($+4.9\%$). White noise did not keep its amplitude: equal noise for the robust estimator was not equal
ordinary noise, and the resampling attenuated white noise more than NPS noise. At the detector input, the tissue noise of
M1 and M3 was 24.1 and 20.6\% below that of the simulator (M2 $+0.5\%$, M4 $+4.2\%$), the lung excess of M1 had fallen
from $+22.9$ to $+6.2\%$, and M3 had gone from $-7.9$ to $-18.5\%$ in the lung. Above 150\,HU this loss was absent: the tissue
noise of all four models was within 4\% of the simulator, and the lung excess was $+36.0$ and $+37.0\%$ for M1 and M2.
Noise matching based on a native-grid robust high-frequency estimator therefore does not necessarily imply equal residual
variance or equivalent noise spectra after detector preprocessing.

\subsection{Effect of simulated exposure reduction}\label{sec:dose}

\begin{figure}[htbp]\centering
\includegraphics[width=0.74\linewidth]{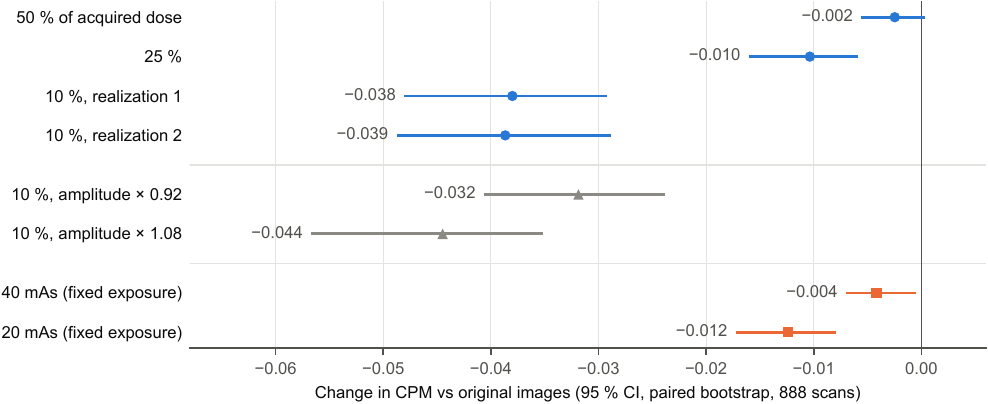}
\caption{CPM change relative to the original scans (888 scans; 95\% CI, paired bootstrap). Circle: fractions of the
original acquired exposure of each scan, with two independent realizations at 10\%; triangle: the 10\% noise with scaled amplitude
(amplitude test); square: fixed target exposures}
\label{fig:dose}
\end{figure}

CPM fell from 0.925 on the original scans to 0.922, 0.915 and 0.887 at 50, 25 and 10\% of the original acquired exposure
(Fig.~\ref{fig:dose}; all values in \SMone, Table~\TabSdose). The primary objective, the change in CPM at 10\%, was $-0.0380$ (95\% CI
$-0.0481$ to $-0.0293$). At 50\%, no decrease with a CI excluding zero was observed ($-0.0025$; $-0.0056$ to $+0.0003$),
which does not demonstrate equivalence. The loss was larger at low false-positive rates (the sensitivity at 1/4 false
positives per scan fell from 0.875 to 0.818, and at 4 false positives from 0.982 to 0.954), and the total number of
false-positive candidates rose by 46\%, from 4707 to 6849. In the operational analysis with per-fold thresholds, the
sensitivity fell from 0.9452 to 0.9182 (1.03 and 1.12 false positives per scan): 36 nodules detected on the original
scans were lost and 4 recovered (at 50\%: 4 and 2; at 25\%: 17 and 4).

The second noise realization reproduced the result (difference between realizations $-0.0007$; 95\% CI $-0.0056$ to
$+0.0064$). Scaling the amplitude by 0.92 and 1.08 moved the loss to $-0.032$ and $-0.044$: a $\pm8\%$ noise error
changes the CPM change by about $\pm0.006$, and the primary result keeps its sign over the whole interval. At fixed
exposures of 40 and 20\,mAs the loss was small: $-0.0042$ and $-0.0124$.

\subsection{Dependence of the estimated robustness on the noise model (hypothesis H1)}\label{sec:h1}

\begin{figure}[htbp]\centering
\includegraphics[width=0.92\linewidth]{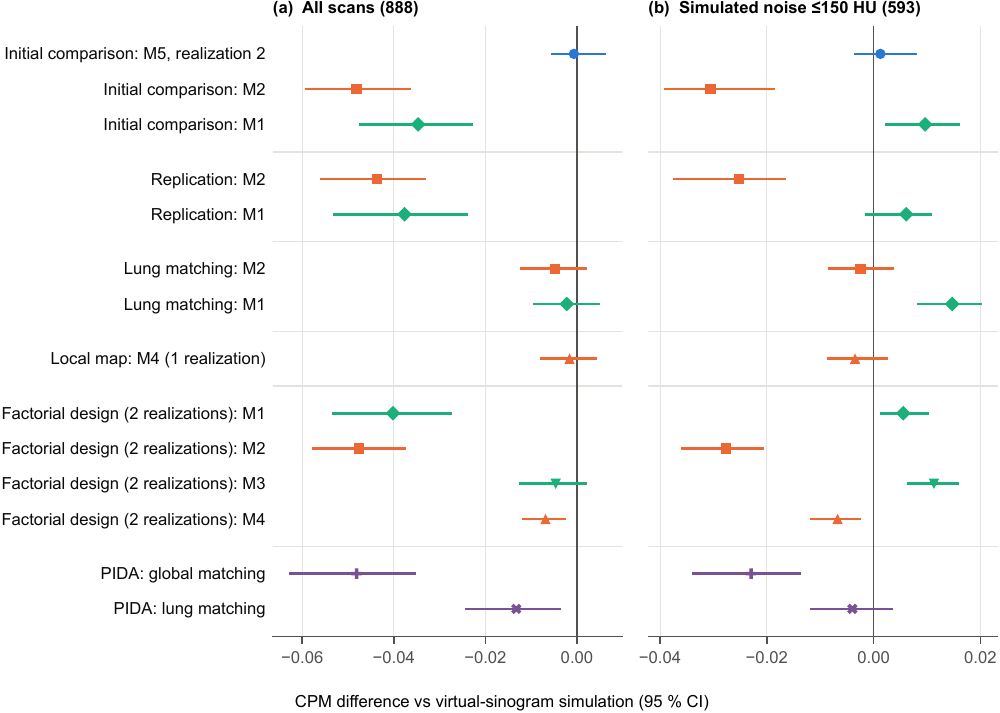}
\caption{CPM difference between the noise models and the virtual-sinogram simulator at 10\% of the original acquired exposure (95\% CI).
(a) All 888 scans; (b) the 593 scans with simulated noise of at most 150\,HU. Lung matching: the tissue-matched noise, scaled to the lung noise of the simulator; factorial design: M1--M4 from the same
random field, mean of two realizations}
\label{fig:core}
\end{figure}

At the same noise measured in soft tissue, the uniform image-domain models produced larger losses than the simulator
(Table~\ref{tab:model}, Fig.~\ref{fig:core}). Relative to the original scans, CPM fell by 0.086 for M2 and by 0.073 for M1, versus 0.038 for the simulator, and the
false-positive candidates reached 2.0 and 1.5 times the 6849 of the simulator. M2 also increased the loss in the scans with simulated noise of at most 150\,HU
($-0.0306$; 95\% CI $-0.0392$ to $-0.0185$). M1 did not increase it in this stratum ($+0.0097$; $+0.0022$ to $+0.0163$),
but departed strongly from the simulator in the scans with higher noise, so that on all scans the difference was
$-0.0347$.

The replication, with realizations new relative to the initial comparison, met both criteria fixed before. In the
$\le150$\,HU stratum, the difference M2 minus simulator was $-0.0252$ (95\% CI $-0.0375$ to $-0.0165$), and on all scans
$-0.0437$ ($-0.0561$ to $-0.0331$).  M1 did not differ from the simulator in the $\le150$\,HU stratum ($+0.0061$; $-0.0017$ to
$+0.0110$). The replication is a technical one: it shows the stability of the result with respect to the random
component of the simulation, on the same dataset and with the same detector, not its reproduction on an independent
sample of patients. In the factorial design, with a common random field and the mean of two realizations, M2 remained
below the simulator ($-0.0276$ in the $\le150$\,HU stratum; $-0.0476$ on all scans), as did global PIDA ($-0.0230$ and
$-0.0481$; Table~\ref{tab:model}).

\begin{table}[htbp]
\caption{CPM difference from the virtual-sinogram simulator (M5) at 10\% of the original acquired exposure, on all scans and in the stratum
with simulated noise of at most 150\,HU (95\% CI). The comparisons are with realization 1 of the simulator, except the
replication (realization 2); in the factorial design, the difference is the mean of the two realizations, each compared
with the simulator realization of the same number. The analyses on kernel strata are in \SMone}
\label{tab:model}
\footnotesize\setlength{\tabcolsep}{4pt}
\begin{tabularx}{\linewidth}{@{}Y c c@{}}
\toprule
Comparison & All (888) & Noise $\le150$\,HU (593) \\
\midrule
\multicolumn{3}{@{}l}{\emph{Bootstrap over scans}} \\
Simulator, realization 2 & $-0.0007$ [$-0.0056$; $+0.0064$] & $+0.0013$ [$-0.0037$; $+0.0081$] \\
Tissue matching, M2 (NPS uniform) & $-0.0482$ [$-0.0594$; $-0.0363$] & $-0.0306$ [$-0.0392$; $-0.0185$] \\
Tissue matching, M1 (white uniform) & $-0.0347$ [$-0.0476$; $-0.0226$] & $+0.0097$ [$+0.0022$; $+0.0163$] \\
Replication, M2 (criteria fixed before) & $-0.0437$ [$-0.0561$; $-0.0331$] & $-0.0252$ [$-0.0375$; $-0.0165$] \\
Replication, M1 (descriptive) & $-0.0377$ [$-0.0533$; $-0.0237$] & $+0.0061$ [$-0.0017$; $+0.0110$] \\
Lung matching, M2 & $-0.0048$ [$-0.0125$; $+0.0023$] & $-0.0025$ [$-0.0086$; $+0.0039$] \\
Lung matching, M1 & $-0.0022$ [$-0.0097$; $+0.0050$] & $+0.0147$ [$+0.0081$; $+0.0203$] \\
Local map, M4, one realization & $-0.0016$ [$-0.0080$; $+0.0044$] & $-0.0035$ [$-0.0087$; $+0.0028$] \\
\midrule
\multicolumn{3}{@{}l}{\emph{Bootstrap over patients; factorial design, common random field, two realizations}} \\
M1, white uniform & $-0.0402$ [$-0.0535$; $-0.0273$] & $+0.0056$ [$+0.0011$; $+0.0104$] \\
M2, NPS uniform & $-0.0476$ [$-0.0580$; $-0.0374$] & $-0.0276$ [$-0.0361$; $-0.0205$] \\
M3, white with local map & $-0.0046$ [$-0.0126$; $+0.0023$] & $+0.0113$ [$+0.0063$; $+0.0160$] \\
M4, NPS with local map & $-0.0069$ [$-0.0121$; $-0.0024$] & $-0.0068$ [$-0.0119$; $-0.0024$] \\
\midrule
\multicolumn{3}{@{}l}{\emph{Bootstrap over patients; the public tool}} \\
Global PIDA & $-0.0481$ [$-0.0629$; $-0.0351$] & $-0.0230$ [$-0.0341$; $-0.0136$] \\
Lung-matched PIDA & $-0.0132$ [$-0.0244$; $-0.0035$] & $-0.0040$ [$-0.0119$; $+0.0036$] \\
\botrule
\end{tabularx}
\end{table}

\begin{figure}[htbp]\centering
\includegraphics[width=0.92\linewidth]{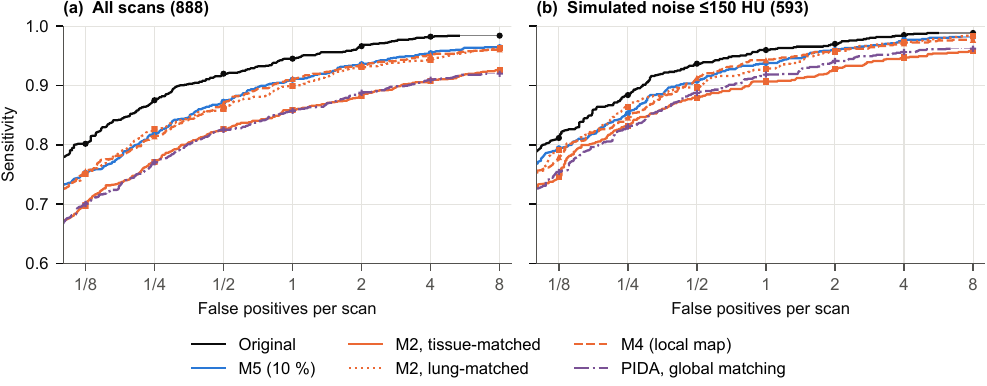}
\caption{FROC curves at 10\% of the original acquired exposure (logarithmic axis of false positives per scan): (a) all 888 scans; (b) the 593
scans with simulated noise of at most 150\,HU. The markers show the seven CPM points; the thin, lighter line at the end of
a curve is the constant extension after the last point reached, used by the official LUNA16 script}
\label{fig:froc}
\end{figure}

The FROC curves (Fig.~\ref{fig:froc}; sensitivity at each point in \SMone, Table~\TabSfroc) show where the difference arises. Exposure reduction lowered
the sensitivity more at low false-positive rates (by 0.049 at 1/8 and by 0.019 at 8 false positives per scan). Relative
to the simulator, tissue-matched M2 had a sensitivity lower by 0.046--0.055 at all points from 1/8 to 4 false positives
per scan, so the difference does not come from a particular region of the curve nor from the extrapolated points.
Global PIDA followed the curve of M2 almost exactly (differences of at most 0.005 up to 4 false positives per scan). The local map brought the curve to within 0.004 of the simulator at all points, and lung matching to within 0.012.

\subsection{Role of the regional noise amplitude (hypothesis H2)}\label{sec:h2}

\textbf{Lung matching.} When the noise of the uniform models was scaled on each scan to the lung noise of the simulator,
the factor applied had a median of 0.707 for M2 (10th--90th percentiles 0.636--0.779) and 0.768 for M1 (0.659--0.924).
The difference M2 minus simulator fell in the $\le150$\,HU stratum to $-0.0025$ (95\% CI $-0.0086$ to $+0.0039$), and
on all scans to $-0.0048$ ($-0.0125$ to $+0.0023$); the ratio $R$ relative to tissue matching was 0.08 and 0.10. The
result fell in the pre-specified category ``95\% CI includes zero'': the data do not demonstrate equivalence. The direct contrast, on the same scans and with the same noise realization, was $+0.0281$ ($+0.0195$ to $+0.0344$) in the
$\le150$\,HU stratum and $+0.0434$ ($+0.0350$ to $+0.0506$) on all scans.
Matching, however, also lowered the tissue noise of the uniform models to about 0.69 of that of the simulator (median
over scans), so two quantities changed at once.

\textbf{Local map, one realization.} The same effect appeared without per-scan scaling, when the amplitude of the NPS
noise varied within the slice according to the local variance map (M4). In the $\le150$\,HU stratum, the difference from the simulator was $-0.0035$ (95\% CI $-0.0087$ to
$+0.0028$; $R=0.11$), and on all scans $-0.0016$ ($-0.0080$ to $+0.0044$), again in the category ``95\% CI includes
zero''.

\textbf{Factorial design.} The main contrast fixed before, $A_\mathrm{NPS}$ in the $\le150$\,HU stratum, was $+0.0209$
(95\% CI $+0.0159$ to $+0.0269$), so the hypothesis is supported according to the rule: at the same NPS texture and the
same tissue noise, distributing the noise according to the local map raised CPM by about 0.021
(Table~\ref{tab:factorial}). This recovered about 76\% of the difference between M2 and the simulator in this stratum ($R=0.755$; 95\% CI 0.636--0.902, 5000 patient-level resamples); per realization, $R$ was 0.81 (0.66--1.02) and
0.69 (0.55--0.90). No resample had a denominator $C_5-C_2$ close to zero (minimum 0.015). Texture nevertheless kept an effect: at
local amplitude, NPS noise lowered CPM by 0.018 relative to white noise ($T_\mathrm{local}=-0.0181$; $-0.0234$ to
$-0.0130$), and the interval does not include zero, so we cannot state that texture no longer matters. The local map
reduced the texture effect from $-0.033$ to $-0.018$ (interaction $\Gamma=+0.0151$; $+0.0109$ to $+0.0208$) without eliminating it. $A_\mathrm{NPS}$ compares two models with the same filter, whereas $T_\mathrm{unif}$ and
$T_\mathrm{local}$ compare white with NPS noise, whose amplitudes, matched on the native grid, differ at the detector input
in this stratum (Table~\ref{tab:stages}); they therefore measure texture together with this difference in amplitude. Under the implemented robust noise-matching convention, the main contrast
associated with NPS shaping was about twice as large as that associated with the local variance map in this stratum
($-0.0256$; $-0.0325$ to $-0.0197$, versus $+0.0133$; $+0.0098$ to $+0.0170$); on all scans, the order reversed ($+0.0381$ for the map, $-0.0048$ for texture). M4 came about four times closer to the simulator than M2, but a small difference remained: $-0.0054$ ($-0.0109$ to
$+0.0002$) in realization 1, $-0.0081$ ($-0.0157$ to $-0.0020$) in realization 2, and $-0.0068$ ($-0.0119$ to $-0.0024$)
for their mean. The earlier run of M4 ($-0.0035$) used another random field, so the change from that estimate is not the
effect of adding one realization to it, and neither estimate shows equivalence. In this stratum, white noise was slightly less harmful than the simulator (M1 $+0.0056$, M3 $+0.0113$). On
all scans, $T_\mathrm{local}$ was close to zero ($-0.0022$), while the stratum-specific contrasts had different directions, indicating substantial heterogeneity across the noise strata: in the scans
with simulated noise above 150\,HU, white noise was more harmful than NPS noise ($T_\mathrm{unif}=+0.0651$), and the local
map mattered most ($A_\mathrm{white}=+0.1139$).

\begin{table}[htbp]
\caption{Contrasts of the factorial texture $\times$ local map design at 10\% of the original acquired exposure (mean of two realizations;
95\% CI from a paired bootstrap over patients). $C_j$ is the CPM of model M$j$; the main contrast, fixed before, is
$A_\mathrm{NPS}$ in the $\le150$\,HU stratum. The two main effects (last rows) were computed afterwards, with the same
resamples, and are descriptive}
\label{tab:factorial}
\footnotesize\setlength{\tabcolsep}{3pt}
\begin{tabularx}{\linewidth}{@{}Y c c c@{}}
\toprule
Contrast & Noise $\le150$\,HU (593) & All (888) & Noise $>150$\,HU (295) \\
\midrule
$A_\mathrm{NPS}=C_4-C_2$, map effect, NPS texture & $+0.0209$ [$+0.0159$; $+0.0269$] & $+0.0407$ [$+0.0315$;
$+0.0506$] & $+0.0932$ [$+0.0675$; $+0.1225$] \\
$A_\mathrm{white}=C_3-C_1$, map effect, white noise & $+0.0057$ [$+0.0028$; $+0.0082$] & $+0.0355$ [$+0.0260$;
$+0.0448$] & $+0.1139$ [$+0.0853$; $+0.1427$] \\
$T_\mathrm{unif}=C_2-C_1$, texture effect, uniform & $-0.0332$ [$-0.0422$; $-0.0261$] & $-0.0074$ [$-0.0173$;
$+0.0021$] & $+0.0651$ [$+0.0385$; $+0.0939$] \\
$T_\mathrm{local}=C_4-C_3$, texture effect, map & $-0.0181$ [$-0.0234$; $-0.0130$] & $-0.0022$ [$-0.0085$;
$+0.0044$] & $+0.0444$ [$+0.0284$; $+0.0644$] \\
$\Gamma=A_\mathrm{NPS}-A_\mathrm{white}$, interaction & $+0.0151$ [$+0.0109$; $+0.0208$] & $+0.0052$ [$+0.0002$;
$+0.0115$] & $-0.0207$ [$-0.0375$; $-0.0027$] \\
$(A_\mathrm{white}+A_\mathrm{NPS})/2$, main effect of the map & $+0.0133$ [$+0.0098$; $+0.0170$] & $+0.0381$ [$+0.0291$;
$+0.0472$] & $+0.1036$ [$+0.0777$; $+0.1309$] \\
$(T_\mathrm{unif}+T_\mathrm{local})/2$, main effect of texture & $-0.0256$ [$-0.0325$; $-0.0197$] & $-0.0048$
[$-0.0127$; $+0.0030$] & $+0.0548$ [$+0.0342$; $+0.0780$] \\
\botrule
\end{tabularx}
\end{table}

At nodule level, with the per-fold thresholds, M2 lost 61 and 63 nodules relative to the simulator in the two
realizations and recovered 9 and 11; M4 lost 19 and 24 and recovered 16 and 14.

\textbf{The public tool.} Global PIDA was as harmful as M2 on all scans ($-0.0481$, versus $-0.0482$), although its lung noise was, in median over scans, 1.361 times that of the simulator (robust estimator, before clipping;
\SMone{} defines this and the other regional ratios). Matched in the lung,
PIDA did not differ detectably from the simulator in the $\le150$\,HU stratum ($-0.0040$; $-0.0119$ to $+0.0036$), but it
did on all scans ($-0.0132$; $-0.0244$ to $-0.0035$), with the tissue noise at only 0.765 of the target. Restricted to the 809 scans whose kernel has an exact equivalent in DICaugment, the differences from the simulator were
similar ($-0.0247$ in the $\le150$\,HU stratum and $-0.0526$ on these scans for global PIDA; \SMone), so the fallback
kernel does not explain the discrepancy.

\textbf{Clipping at $-1024$\,HU.} On all 888 scans, clipping changed 5.2\% of the lung voxels for the simulator, 8.7 and 10.2\% for M1 and M2, and 4.3 and
5.4\% for M3 and M4 (medians over scans), and shifted the mean of the added noise from practically zero to $+2.6$\,HU for
the simulator, $+5.0$ and $+6.5$\,HU for M1 and M2, and $+2.0$ and $+2.8$\,HU for M3 and M4. In the BONE scans it reached
21.6\% of the voxels for the simulator and 29.3--29.6\% for the uniform models, with shifts of $+29.3$\,HU and $+56.7$ to
$+59.0$\,HU. The lung noise of M2 was 1.39 times that of the simulator before clipping and 1.34 times after it (M4: 1.01
in both cases), so on LUNA16 clipping hides only a small part of the lung excess.

\textbf{Stratum threshold.} The conclusions did not depend on the 150\,HU threshold (\SMone, Table~\TabSthreshold). The
difference M2 minus simulator was negative, with a CI excluding zero, at every threshold between 100 and 200\,HU
($-0.0317$ to $-0.0256$), as in the replication and for global PIDA. Lung matching and the local map with one
realization kept intervals including zero at every threshold.

\subsection{Acquisition strata and nodule stability}\label{sec:strata}

\begin{figure}[htbp]\centering
\includegraphics[width=0.86\linewidth]{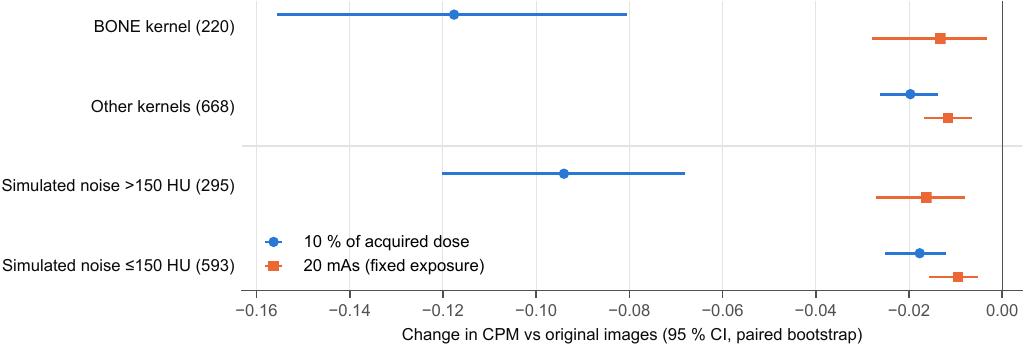}
\caption{CPM change by acquisition stratum at 10\% of the original acquired exposure and at 20\,mAs (95\% CI, paired bootstrap; no
scan excluded). Circle: 10\% of the original acquired exposure; square: 20\,mAs. The number of scans in each stratum is given in parentheses. }
\label{fig:strata}
\end{figure}

The loss at 10\% depended strongly on the acquisition (Fig.~\ref{fig:strata}). In the BONE-kernel scans, CPM fell by
0.118 (95\% CI 0.080--0.156), versus 0.020 (0.014--0.026) in the others, with an interaction of $-0.098$ ($-0.136$ to
$-0.060$). In the scans whose simulated noise exceeded 150\,HU, the loss was 0.094 (0.068--0.120), versus 0.018
(0.012--0.025) in the rest, with an interaction of $-0.076$ ($-0.103$ to $-0.049$). At 10\%, the simulated noise in the BONE scans had a median of 289\,HU (range 132--1098\,HU). At 20\,mAs the loss remained small in every stratum. Kernel, manufacturer, slice
thickness, initial exposure and the resulting noise are correlated in LUNA16; the strata describe an association, not a
causal effect of the kernel.

Two realizations of the simulator gave practically the same CPM ($-0.0007$), but not the same nodule losses. At the
common threshold 0.4312 (supplementary analysis), of the 44 nodules lost in the first realization only 28 were also lost
in the second, which had 11 losses of its own; in total, 55 nodules were lost at least once. Losses were more frequent
for nodules below 6\,mm, for juxtapleural nodules and in the BONE scans (details in \SMone).

\section{Discussion}\label{sec:discussion}

The central result concerns the evaluation method, not the detector. At the same noise in soft tissue, NPS noise with
uniform amplitude roughly doubled the estimated CPM loss of the detector, the difference persisted with new noise
realizations, and a public augmentation tool with stationary noise produced the same discrepancy. Equalizing the lung
noise or introducing spatial variation of the amplitude improved the agreement, which supports the hypothesis that
regional noise mismatches contribute substantially to the observed differences. A robustness experiment may thus measure,
in part, the properties of the noise simulator, and a global match made in soft tissue does not guarantee a fair test in
the region where detection takes place.

The validation indicates the direction of the effect. On the Mayo patients, the uniform models calibrated in tissue put
23--25\% more noise in the lung than the reference after clipping, and still 20--24\% more at the detector input; the
separation held in all 30 mask configurations. The local map brought the same image-domain noise to $+1.1\%$ in the lung
(M4), so the problem is not noise insertion in the image as such, but stationary amplitude calibrated in soft tissue. The
factorial design quantifies this contribution: at the same NPS texture, the local map recovered about 76\% (95\% CI
64--90\%) of the observed difference between the uniform NPS model and the simulator in the main stratum. This is a recovered share of an observed discrepancy, not a causal share. The remaining discrepancy may reflect
residual differences in noise magnitude, texture, clipping, axial correlation, or their interactions.

In the moderate-noise stratum, under the implemented matching convention, the absolute average contrast associated with noise texture was larger than that
associated with the local variance map (main effects $-0.026$ and $+0.013$); the map mattered more at NPS texture
($\Gamma=+0.015$), and white noise was even less harmful than the simulator. On all scans the order reversed, and above 150\,HU the texture effect changed sign ($+0.055$). Regional amplitude and texture therefore interact, and
neither consistently dominates the other. We keep the emphasis on amplitude because it is the property that global matching sets by construction and that a
validation in the lung can check, not because it explains most of the effect in every stratum.

Part of the texture effect may not be texture as such. In the moderate-noise stratum, the detector resampling attenuated
white noise, so that at the input white noise with the local map had 18.5\% less lung noise than the simulator, and NPS
noise with the same map 4.9\% more. This is consistent with white noise appearing less harmful than the simulator in this
stratum, and it means that the texture contrasts there also contain a difference in amplitude, which our design does not
separate. The reversal above 150\,HU, where the amplitudes at the input were close, is not explained in this way. The
contrast that tests H2 compares two models with the same filter and is not affected. The detector was also trained with
white Gaussian noise (Section~\ref{sec:detector}), and we did not test a detector trained without it. The results
therefore describe the interaction between the noise model, the matching estimator, the preprocessing and the training
history of this detector, not only the noise itself.

Two caveats limit the mechanistic interpretation. First, the local map comes from the same virtual geometry and the
same $I_0$ as the simulator, so the agreement between M4 and M5 on LUNA16 is partly expected and is not an independent
validation. The Mayo validation shows that the map also improves the agreement with a reference external to the simulator, but M4
remains an experimental implementation intended to study the mechanism. Second, clipping at $-1024$\,HU changes at once the amplitude, the distribution and the mean of the noise. It affects the
uniform models more, with a shift of the lung mean about 2--3 times larger than for the simulator, and on Mayo the
agreement of the simulator with the reference in the lung is reached only after it. The stage-by-stage audit shows that
clipping does not create the excess of the uniform models over the simulator and does not remove it before the detector
input, but we report no detection results with a common clipping convention, so its share of the CPM differences remains
unknown. Lung matching, in turn, also changed the tissue noise.

The second result concerns the definition of the test condition. The same 10\% fraction produced a loss of 0.118 in the
BONE scans and of 0.020 in the others, whereas the fixed exposures of 40 and 20\,mAs gave small losses in all strata. The
loss followed the resulting noise and the reconstruction characteristics more than the nominal exposure fraction. An important part of the loss at 10\% comes from scans whose simulated noise reached hundreds of HU; for the BONE scans
(median 289\,HU), 10\% of the original acquired exposure is a stress test rather than a plausible clinical protocol. There
the Gaussian approximation in the log domain becomes questionable, and clipping distorts the distribution. We kept these scans in the main analysis and reported them by stratum, because excluding them retrospectively would have changed the cohort selectively.

The third result concerns the nodules. Two almost identical CPM values did not guarantee detection of the same
nodules: between two realizations of the simulator, about half of the nodules lost at least once (27 of 55) were lost
in only one realization. A list of ``lost nodules'' from a single noise realization therefore contains a substantial random component. Lesion-level vulnerability is the subject of a separate paper in preparation, which uses the same detector and the same
simulated conditions.

Relative to the closest works (Table~\ref{tab:positioning}), our study adds the comparison between noise models at equal
amplitude in tissue, on the same detector and the same cohort, the validation of the lung noise against a
projection-domain reference, and controlled interventions on the regional distribution. The augmentation proposed by Mostofa and colleagues~\cite{mostofa2026} uses stationary noise, and the authors name this as
a limitation; its DICaugment implementation, used in our configuration and outside the purpose of augmentation,
reproduced under tissue matching the discrepancy of the uniform NPS model. This result does not extend to all methods
based on PIDA or on the NPS. PIDA also repeats the same field on all slices, and our design does not separate the effect of this axial correlation from
that of the NPS kernel and of clipping. Soliman estimated
the effect of dose through Gaussian noise added to the image~\cite{soliman2026}; our data suggest that the size of such
an estimate can depend on the noise model and on its regional distribution, so the ranking between the effect of dose
and that of the kernel or of the slice thickness should be read relative to the noise model used. The preprint~\cite{soliman2026b} found the noise effect mainly in nodules below 6\,mm, as did our nodule-level
analysis. Other simulation
methods validated against real acquisitions reported errors of the noise level of about 3--6\%, on phantoms and on
patients~\cite{alsaihati2025,pcd2024}, smaller than the error of our simulator in soft tissue ($-7.7\%$).

For robustness studies based on simulated exposure reduction, the results suggest four practices: validating and reporting the noise
in the anatomical region of the task, including the ratio of lung to tissue noise, not only in soft tissue; describing
the test condition by the resulting noise or exposure, not only by an exposure fraction; reporting the FROC curves and the
operating points actually reached alongside the CPM; and using several noise realizations when reporting nodule-level
results.

The study has several limitations. The Mayo reference is itself a projection-domain simulation, from a single
manufacturer (two Siemens models) and with a single kernel (B50f, 1.5\,mm), whereas LUNA16 comes largely from GE, with
different kernels; validity for other kernels, in particular BONE, is not established. Repeated physical acquisitions at several exposures are missing, so we compare estimates produced by simulators, not estimates against a physical truth. The simulator underestimates the
tissue noise ($-7.7\%$), with wide individual agreement, and did not meet the criterion on the small phantom; the
amplitude test shows that a $\pm8\%$ error moves the primary result by about $\pm0.006$, but it does not cover the
texture or the lung-to-tissue ratio. The simulator is a 2D fan-beam approximation on reconstructed images: it uses a
monoenergetic conversion, does not model the helical or cone-beam geometry, assumes filtered backprojection
reconstruction, expresses the correlation along $z$ in slices, so that its physical width varies with the slice spacing
(Section~\ref{sec:simulator}), an effect on detection that we did not quantify, and clips at $-1024$\,HU; it does not represent commercial
reconstruction algorithms (iterative or learning-based). Models M1--M4 are our implementations, with fewer calibrated parameters than the simulator. The regions were defined by intensity windows: across 30 mask configurations the separation between uniform and
local or projection-domain amplitude held, but the agreement of M3 and M4 within 10\% did not hold in two of them. The
audit along the processing chain used a subset of LUNA16 and measured the noise, not detection. A
single detector was studied, trained with noise and smoothing augmentation; we did not evaluate a second detector or
the variant without augmentation, so the conclusions are restricted to the detector studied, and the intervals do not
include the variability of training. The detector configuration was chosen on the test folds, before the study, and the detector was not run on the Mayo images, so the simulator, validated as noise, serves as the CPM reference without a detection test on images with projection-domain noise. The analyses were formalized after the first results; the replication is technical (new noise
realizations on the same scans), so it does not remove the bias of a 150\,HU threshold chosen after inspecting these
data, although the results did not depend on the threshold between 100 and 200\,HU. Exposures are expressed in mAs, which is not comparable across scanners, voltages and patient sizes. The LUNA16 standard includes only consensus nodules of at least 3\,mm. The observational analysis of natural noise (\SMone) showed an association that is no longer observed after adjustment for kernel,
manufacturer and slice thickness, so it cannot support the simulation.

\section{Conclusions}\label{sec:conclusions}

For the 3D lung nodule detector evaluated, the robustness estimated under simulated exposure reduction depended on the
regional distribution of the noise magnitude and on the noise texture. With the noise matched only in soft tissue, the
stationary NPS model departed substantially from the virtual-projection simulator: in the main stratum, $-0.031$ in the
initial comparison and $-0.025$ in a technical replication on the same scans. Lung noise matching and a spatially
varying amplitude reduced this discrepancy substantially; at NPS texture, the local variance map recovered about 76\%
(95\% CI 64--90\%) of it. The lung excess of the uniform models persisted up to the detector input. Under the matching convention used, the factorial analysis nevertheless showed a persistent difference between white and NPS noise, part of which may reflect the attenuation of white noise by the detector
resampling, and an interaction between texture and regional amplitude, so neither factor consistently dominated across the
noise strata. Agreement
with the virtual-projection simulator does not establish equivalence with a physical CT acquisition, nor with the
performance of the detector under a real reduction of exposure. The results support including the anatomical regions
relevant to the task, the ratio of regional noise levels, the noise texture and the distortions introduced by
preprocessing in the validation of low-dose CT simulators used to assess the robustness of AI systems. Other detector
architectures, reconstruction protocols and independent clinical acquisitions remain to be evaluated.

\end{document}